\documentclass{article}

\usepackage[dblblindworkshop, final]{neurips_2026}
\workshoptitle{Long-Context Foundation Models}

\usepackage[utf8]{inputenc} %
\usepackage[T1]{fontenc}    %
\usepackage{hyperref}       %
\usepackage{url}            %
\usepackage{booktabs}       %
\usepackage{amsfonts}       %
\usepackage{nicefrac}       %
\usepackage{microtype}      %
\usepackage{xcolor}         %

\usepackage{bm}
\usepackage{multirow}
\usepackage{pifont}
\usepackage{algorithm}
\usepackage{algpseudocode}
\usepackage{wrapfig}
\usepackage{colortbl}

\usepackage{amsmath}
\usepackage{amssymb}
\usepackage{mathtools}
\usepackage{amsthm}
\usepackage[most]{tcolorbox}
\usepackage{graphicx}
\usepackage{subcaption}
\usepackage{hyperref,xcolor}
\usepackage[capitalize,noabbrev]{cleveref}
\theoremstyle{plain}

\theoremstyle{definition}

\theoremstyle{remark}

\definecolor{midnightgreen}{rgb}{0.0, 0.29, 0.33}
\definecolor{deepgreen}{HTML}{055c29}
\definecolor{deeppurple}{HTML}{7030a0}
\definecolor{deepblue}{HTML}{171d91}
\definecolor{brown}{HTML}{843c0c}
\definecolor{shadered}{HTML}{ffe5e5}
\definecolor{shadegreen}{HTML}{e5f7ed}
\definecolor{msftBlack}{RGB}{0,0,0}
\definecolor{lightred}{RGB}{255,163,163}
\definecolor{deepred}{RGB}{153,0,0}

\definecolor{barblue}{RGB}{90,120,180}
\definecolor{barorange}{RGB}{225,124,5}

\newcommand{\methodname}{AML}

\newcommand{\macroGrad}{\widehat{\mathbf g}^{\mathrm{Macro}}}
\newcommand{\microGrad}{\widehat{\mathbf g}^{\mathrm{Micro}}}
\newcommand{\alignGrad}{\widehat{\mathbf g}^{\mathrm{Align}}}
\newcommand{\grad}{\widehat{\mathbf g}}

\newcommand{\macroLOO}{\Bar{\mathbf g}^{\mathrm{Macro}}}
\newcommand{\microLOO}{\Bar{\mathbf g}^{\mathrm{Micro}}}

\definecolor{softblue}{RGB}{30, 90, 160}
\hypersetup{
  colorlinks=true,
  linkcolor=deepred,
  citecolor=softblue,
  urlcolor=magenta
}
\title{Adaptive Macro Learning}

\author{%
  Richa Rastogi\thanks{Correspondence to \texttt{rr568@cornell.edu}.} \quad Thorsten Joachims\\
  Department of Computer Science, Cornell University\\
  }

\begin{document}

\maketitle

\begin{abstract}
Interactive learning for long-horizon tasks, such as LLM-based agentic tasks, recommender systems, and dialogue systems is crucial for real world deployment.
In many of these systems, the primary objective of interest is available after a long horizon (e.g., episode outcome of a web shopping agent, outcome after multi-turn interaction in a recommender system) but optimizing for this macro outcome is difficult due to sparse rewards, credit assignment issues, and long context. To overcome these challenges, recent research proposes heuristics that use dense micro feedback with sparse macro feedback.   
In this work, we study and identify the conditions where micro feedback can improve the macro objective of interest. We then propose a principled method to leverage rich but imperfect micro feedback such that the overall gradient update improves the macro level performance.
Empirical analysis on a synthetic task shows that our method adapts under varying conditions and remains competitive while learning more efficiently than existing baselines.
\end{abstract}

\section{Introduction}
Real world applications are increasingly interested in beneficial outcomes over a long horizon. These systems present short term feedback and we wish to leverage it while still optimizing for the primary longer term objective.
Prior research in recommender systems, conversation systems and recently LLM agents has shown that short term feedback can be misaligned with the longer term objective \cite{rastogi2026multiscale, zhang2026isdpoinstanceleveladaptiveselfdistillation, wang2026subgoaldrivenframeworkimprovinglonghorizon}. For instance, engagement in recommender systems is abundant, but over optimizing it can adversely affect user retention. In multi-turn conversations, LLMs get lost after a few turns, with the final turn accuracy decreasing as the turns increase.

Policy optimization for long horizon is challenging due to credit assignment, delayed rewards for individual actions, and sparse terminal outcomes. 
Recent literature explores a variety of short term feedback in the form of developing process reward models, progress rewards \cite{wang2025sparlreinforcingllmagents} for individual actions, and self-distillation methods that optimize for token level distillation loss via teacher forcing. These works propose dense step level or token level reward shaping to improve the performance of terminal outcomes. However, recent research shows that the abundant but rich short term feedback obtained via these methods can also degrade terminal performance. For instance, \cite{zhang2026isdpoinstanceleveladaptiveselfdistillation} reports misalignment of distillation token level loss and terminal outcome loss. More generally, \cite{rastogi2026multiscale} demonstrates a conflict in macro and micro feedback in a variety of real world settings. 

In this work, instead of reshaping or learning dense micro rewards, we study how to leverage existing micro feedback to improve the macro performance. While previous works \cite{zhang2026isdpoinstanceleveladaptiveselfdistillation, feng2026groupingroup} have proposed heuristics for combining the two, the mechanism for how and why these heuristics work has not been demystified. We note two key insights in the structure of this problem (i) micro level optimization is an auxiliary task that may help or hurt the primary task of optimizing for terminal (macro) level outcome (ii) the auxiliary task is easier and has lower variance due to abundantly available micro feedback, while the main task of macro optimization has high variance due to sparse terminal outcomes. 
Motivated by these insights, we introduce \textbf{Adaptive Macro Learning} (\methodname{}) as a principled method for adapting the gradients to improve macro performance. We show that existing heuristics are a special case of \methodname{} under different environment dynamics.
Concretely, \methodname{} integrates micro level learning in two ways. It uses micro gradient (i) conditional on the alignment with the macro gradient and (ii) as a control variate to reduce the sampling variance of macro gradients.

\section{Preliminaries}
\label{sec:background}
We consider a general setting in which an LLM policy interacts with an environment to complete multi-step tasks based on a task description $x\in p(X)$. At each discrete time step $t = 1, 2, \dots, T$, a state $\bm{s}_t \in \mathcal{S}$ is observed and the policy generates a textual action $\bm{a}_t$.
The environment then returns a scalar reward $r_t \in \mathbb{R}$ and the next state $\bm{s}_{t+1}$. 
The policy $\pi_\theta(\bm{a}_t | \bm{s}_t, x)$ is parameterized by $\theta$, which defines a distribution over outputs conditioned on the current state $\bm{s}_t$. In many realistic scenarios, the environment may provide sparse or delayed rewards (e.g., success and failure signals at the end of an episode) or weak feedback signals for intermediate steps. Each trajectory $\bm{\tau}_i$ receives a scalar reward $R(\bm{\tau}_i)$ reflecting the overall quality or success of the generated outcome. The goal of the agent is to maximize the expected long term reward $\mathbb{E}_{\tau_i \sim \pi_{\theta}}[R(\tau_i)]$. 
To analyze the update per optimization step, we discuss the gradient estimators for a given prompt $x_i$.

\textbf{Gradient Estimators}~~
Let the advantage for a trajectory $\tau_i$ be computed either via a group-based baseline (GRPO) or a value-based baseline (PPO). Then the macro gradient for the trajectory is given by,
\begin{equation}
    \macroGrad_i = A^{\text{Macro}}_{i} \sum_{t=1}^{T} \nabla_{\theta}\log \pi_{\theta}(a_{i,t}|s_{i,t})
\end{equation}
and the micro gradient for the trajectory is given by,
\begin{equation}
    \microGrad_i = \sum_{t=1}^{T} A^{\text{Micro}}_{i,t} \nabla_{\theta}\log \pi_{\theta}(a_{i,t}|s_{i,t})
\end{equation}
The key difference is that while macro advantage $A^{\text{Macro}}_{i}$ is the same for every step $t$ in the trajectory $\tau_i$, the micro advantage $A^{\text{Micro}}_{i,t}$ is an advantage per step $t$. The macro level optimization is also a harder learning problem leading to high variance of  $A^{\text{Macro}}_{i}$, while micro optimization is an easier task leading to dense and low variance $A^{\text{Micro}}_{i,t}$.

To leverage dense step level feedback, prior research \cite{jin2025empiricalstudyreinforcementlearning} proposed aggregating rewards as $r_t + \beta R(\tau)$ for individual steps. This mixes the micro and macro rewards. More recently, \cite{feng2026groupingroup, Wei2025ReinforcingMR} aggregate micro and macro advantages as a weighted combination of
\begin{equation}
    A^{\text{Macro}}_{i}+ \beta A^{\text{Micro}}_{i,t}.
\end{equation}
where $\beta=1$ or selected via a heuristic.
This implies that the overall objective uses a weighted combination of the gradients, since each step $t$ shares the same score vector $\nabla_{\theta}\log \pi(a_{i,t}|.)$. 
\begin{equation}
    \grad_i = \macroGrad_i + \beta \microGrad_i \label{eq:grad_mix}
\end{equation}
However, the primary objective is the macro outcome observed at the end of the trajectory. Mixing the gradients with a heuristic as in Eq.~\ref{eq:grad_mix} changes the primary objective to optimize. Instead, we propose to adaptively use the micro gradient.

\section{Adaptive Macro Learning}
We want to leverage the micro gradient in a principled way to improve the macro objective. To do so, we first identify two conditions.
First, when the micro and macro gradient estimators are aligned, the micro gradient estimator can improve credit assignment. 
Second, even when the two gradient estimators are not aligned, using a centered micro gradient estimator as a control variate can reduce the macro variance without changing the direction of the expected macro update.

\begin{figure*}[t!]
\centering
    \includegraphics[width=1.0\linewidth, keepaspectratio, trim = 0.5cm 20.0cm 2.5cm 1.5cm, clip]{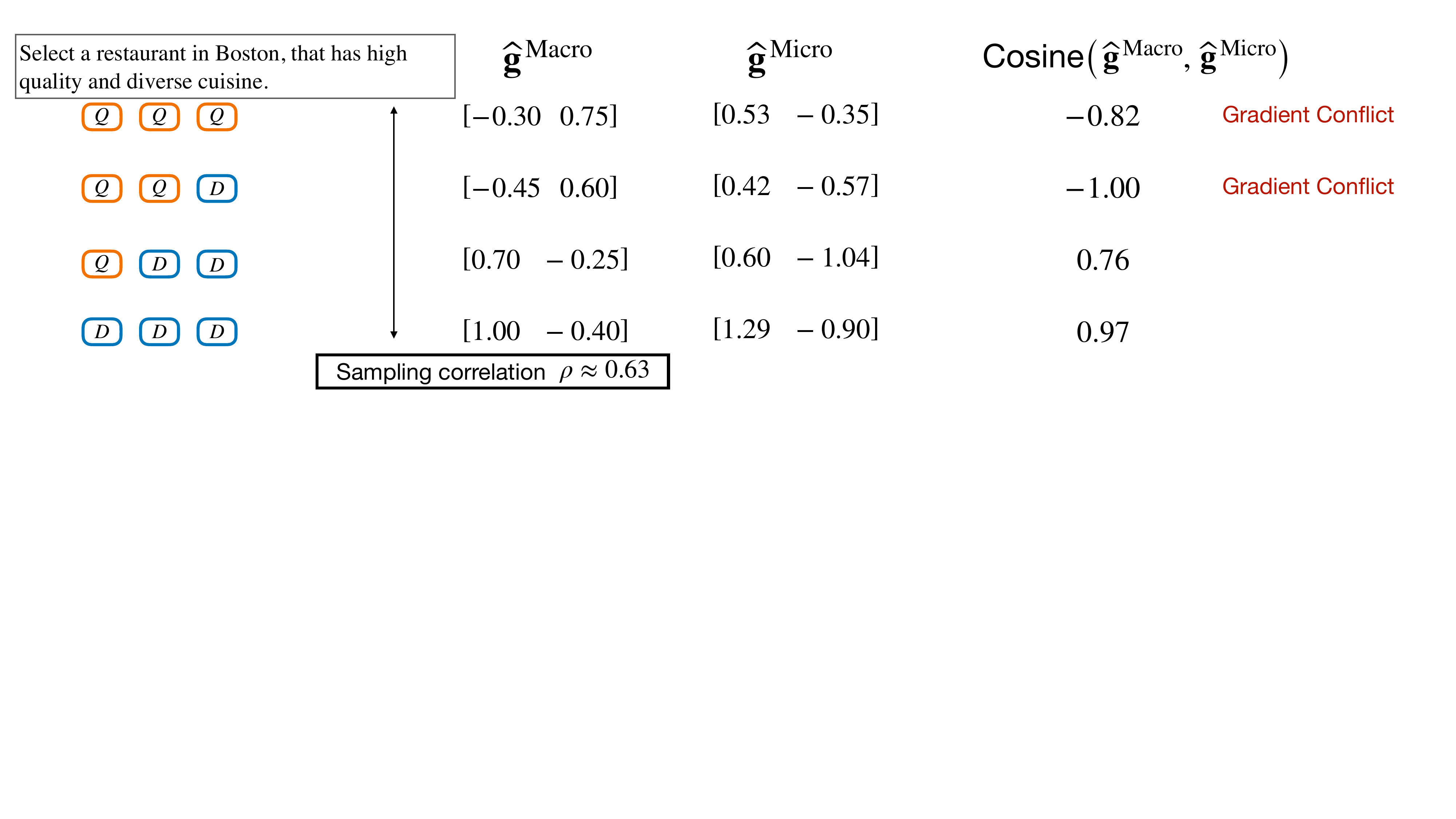}
    \vspace{-5mm}
    \caption{\normalfont{An illustrative example with two possible action choices at each step $\{Q$:a highly rated restaurant from the dominant cuisine, $D$:a lower-rated restaurant that adds cuisine diversity$\}$. Micro reward $r_t=1$ when action is $Q$ and 0 otherwise, representing a high micro reward for high quality choice but no preference for diversity. The macro reward $R(\tau)=1$ when at least two high quality choices belonging to two different choices.}}
  \label{fig:illustrative_ex}
\vspace*{-3mm}
\end{figure*}

Consider the following illustrative example in Figure~\ref{fig:illustrative_ex}, where the task is to recommend restaurants and the two possible actions at each step are $\{Q$: a highly rated restaurant from the dominant cuisine, $ D$: a lower-rated restaurant that adds cuisine diversity$\}$. For ease of illustration, we consider a short horizon of three timesteps, and illustrate gradients as 2-dimensional vectors. 
The figure shows that trajectories 1 and 2 have a gradient conflict with $\left(\macroGrad\right)^\top
\microGrad < 0$ while trajectories 3 and 4 vary in the magnitude of gradient alignment.
It also shows that the sampling variation among the four trajectories is such that the lower variance of micro gradient samples can be used to reduce the variance of macro gradient even when the two gradients conflict. This is because the normalized trace of $Cov(\macroGrad, \microGrad)$ is approximately 0.63, implying that their sampling variations are correlated.

\vspace{-5pt}
\subsection{Macro Micro gradient conflict}
Heuristics such as using only the macro gradient when it is nonzero \cite{zhang2026isdpoinstanceleveladaptiveselfdistillation} do not leverage micro gradients when they align with the non-zero macro gradients. Similarly, optimizing only micro feedback \cite{2025sdgrl} performs well in datasets where there is no gradient conflict.

We propose to use micro gradient conditional on the magnitude of gradient alignment. Concretely, for a minibatch with $B$ prompts, we define the prompt $x_i$'s gradient estimator as,
\begin{eqnarray}
&\alignGrad_{i} = \macroGrad_{i} + \underbrace{\beta ~\microGrad_{i}}_{\text{macro-micro alignment}} ~,~
\beta = \biggl [ \frac{\left(\macroLOO \right)^{\top} \microLOO}{\lVert\macroLOO \rVert \lVert\microLOO \rVert + \epsilon} \biggr ]_{+} \label{eq:alignment_cond} \\ &\text{where}~~ \macroLOO=\frac{1}{B}\sum_{j}  \macroGrad_{j}~~,~~ \microLOO=\frac{1}{B}\sum_{j}  \microGrad_{j}  \nonumber
\end{eqnarray}
The coefficient $\beta$ is estimated from the macro and micro gradients of all prompts in the batch. It measures their positive cosine alignment, where $[z]_{+}=\max(0,z)$ operator in Eq.~\ref{eq:alignment_cond}. When the gradients are strongly aligned, the micro gradient receives a large weight, and when they conflict, its weight approaches zero. 

This formulation has several advantages. First, $\beta$ is a continuous measure of macro–micro gradient agreement rather than a binary routing decision. Second, pooling gradients from other prompts allows for transfer of gradient alignment even when a single prompt on its own may not contain information. 
Finally, estimating gradient agreement from other prompts is more reliable than estimating it from a single prompt group or an individual trajectory, which can be unreliable.
\vspace{-5pt}
\subsection{Micro gradient as a control variate}
Our second insight is that even when the gradients conflict, if the sampling variance of micro gradients explains the sampling variance of macro gradients, then we could use the micro gradient as a control variate
\begin{eqnarray}
    \grad_i = \alignGrad_i  + \underbrace{c ~\big(\microGrad_i-\mathbb{E}_{a \sim \pi}[\microGrad_i]\big)}_{\text{micro as control variate}~~~\mathcal{Z}} ~,~ c = -Cov(\alignGrad, \microLOO)\big[{Var( \microLOO )}^{-1}\big] \label{eq:cv_estimator}
\end{eqnarray}
where the expected micro gradient $\mathbb{E}_{a \sim \pi}[\microGrad]$ is the micro gradient marginalized over all the actions $a$. An exact expectation of the micro gradient would preserve the $\alignGrad$ gradient update direction since $\mathbb{E}_{a \sim \pi}[\mathcal{Z}]=0$ even when the micro update direction conflicts with the macro update direction.
Recent work \cite{zeng2026shrinking} proposes to reduce the variance of GRPO by using group based reward baseline as a control variate for GRPO. They do not study macro micro relationship or how to leverage the micro feedback. In contrast,
the control $\mathcal{Z}$ in our formulation in Eq.~\ref{eq:cv_estimator} predicts part of the variation in the sparse macro gradient by using the dense micro gradient.

\begin{figure}[t]
    \centering
    \begin{subfigure}[b]{0.49\textwidth}
        \includegraphics[width=\linewidth]{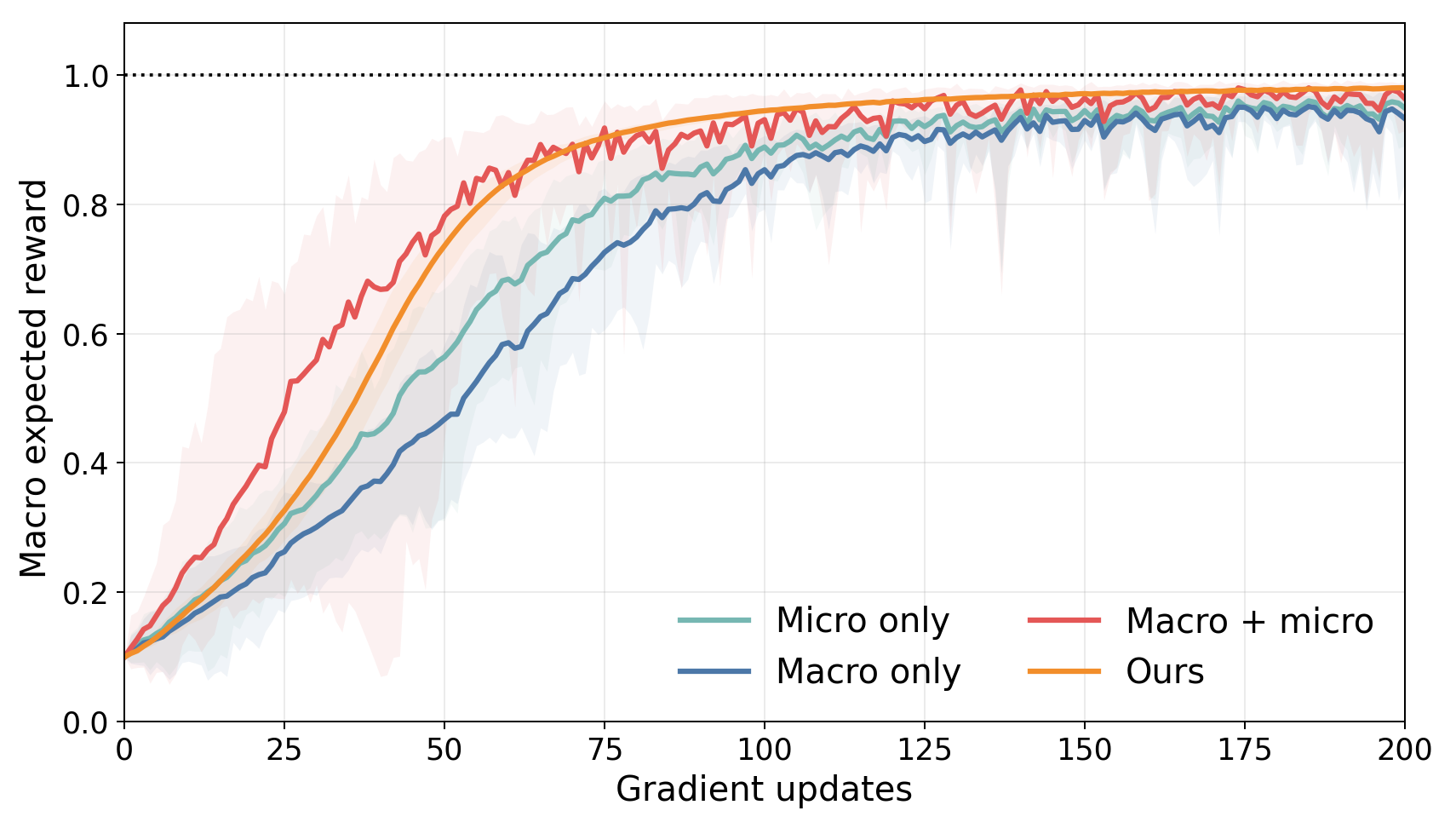}
        \caption{No gradient conflict}
        \label{fig:result-a}
    \end{subfigure}
    \hfill
    \begin{subfigure}[b]{0.49\textwidth}
        \centering
        \includegraphics[width=\linewidth]{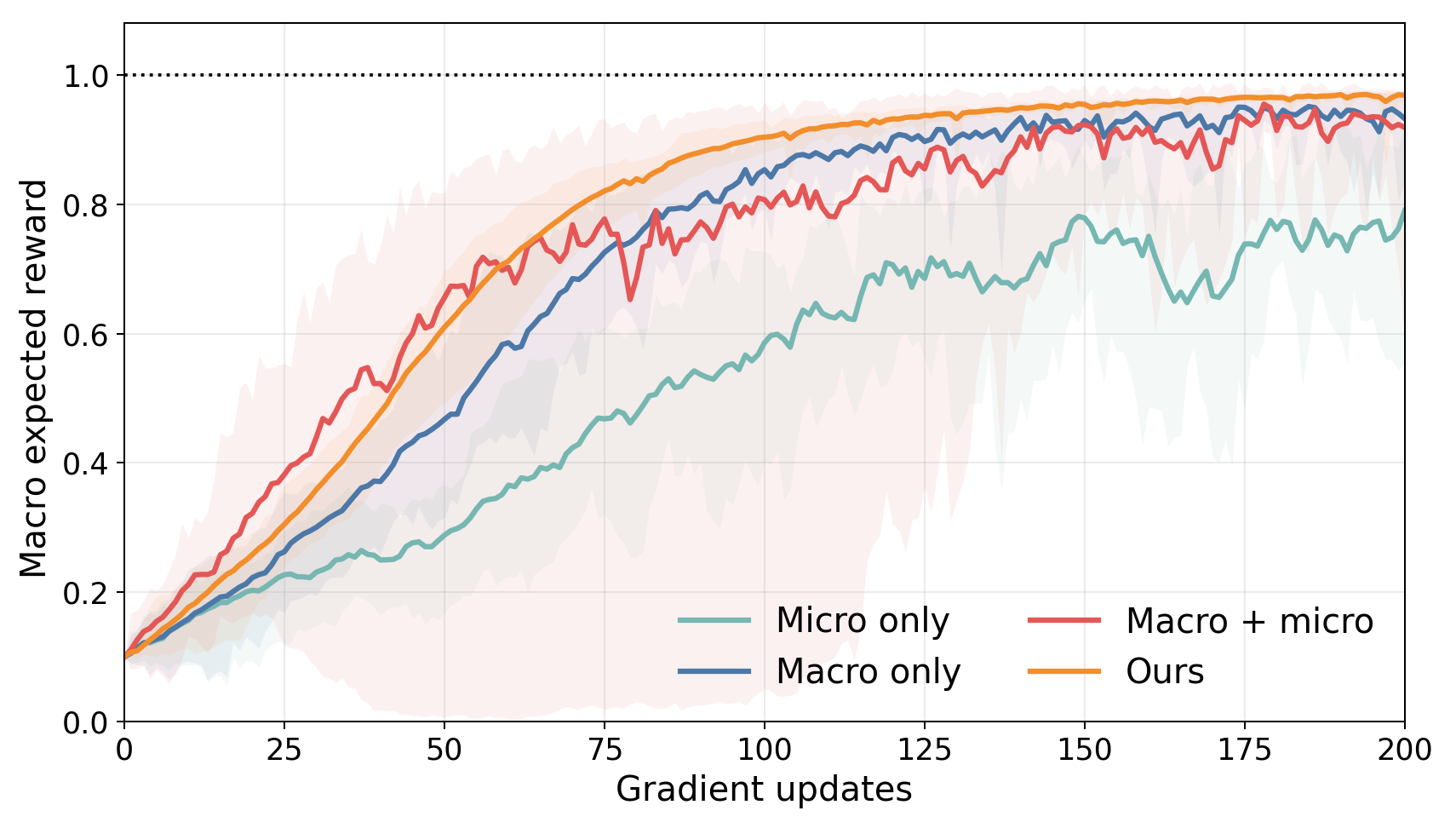}
        \caption{Low gradient conflict}
        \label{fig:result-b}
    \end{subfigure}
    
    \vspace{0pt} %
    
    \begin{subfigure}[b]{0.49\textwidth}
        \centering
        \includegraphics[width=\linewidth]{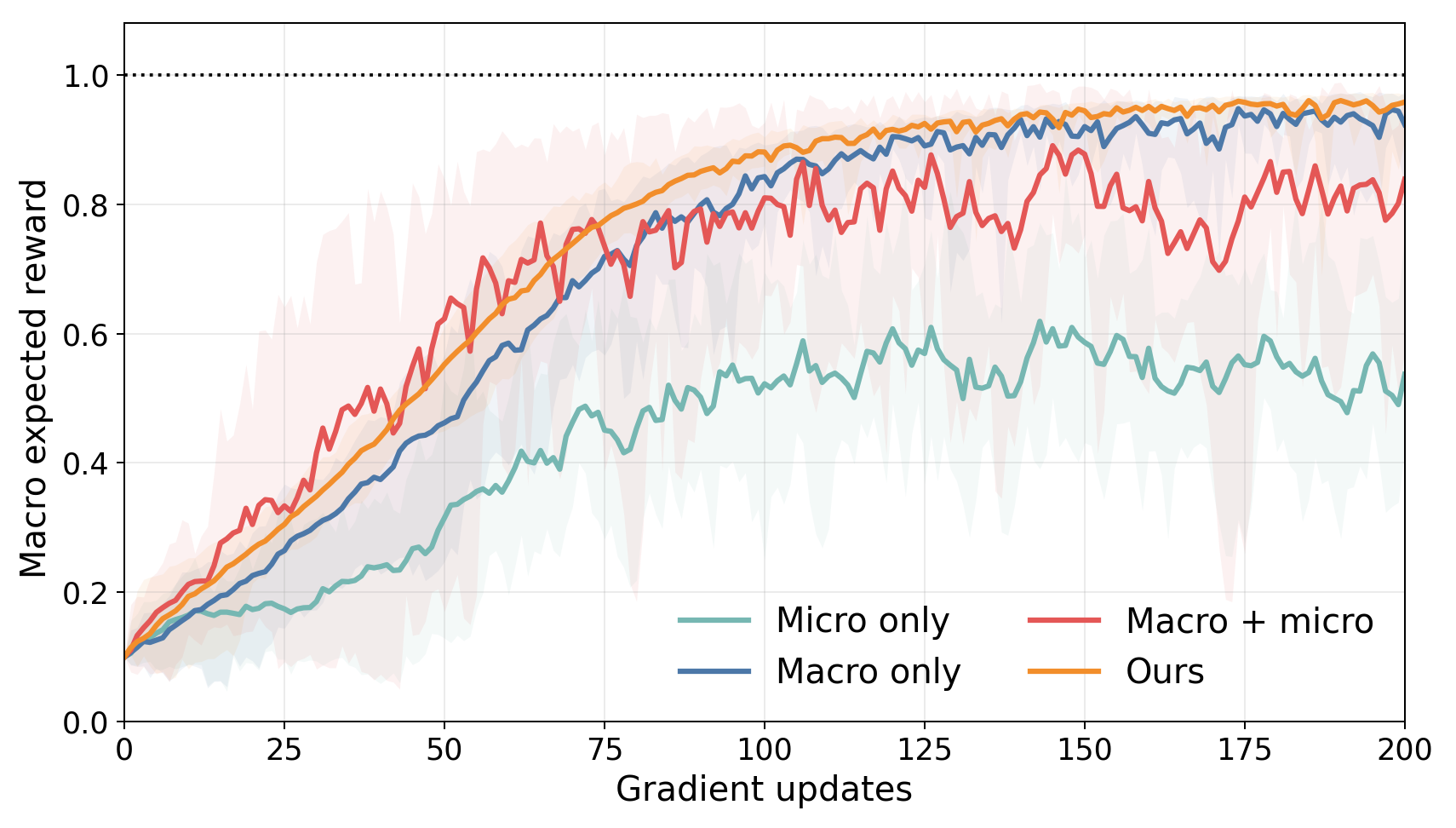}
        \caption{Medium gradient conflict}
        \label{fig:result-c}
    \end{subfigure}
    \hfill
    \begin{subfigure}[b]{0.49\textwidth}
        \centering
        \includegraphics[width=\linewidth]{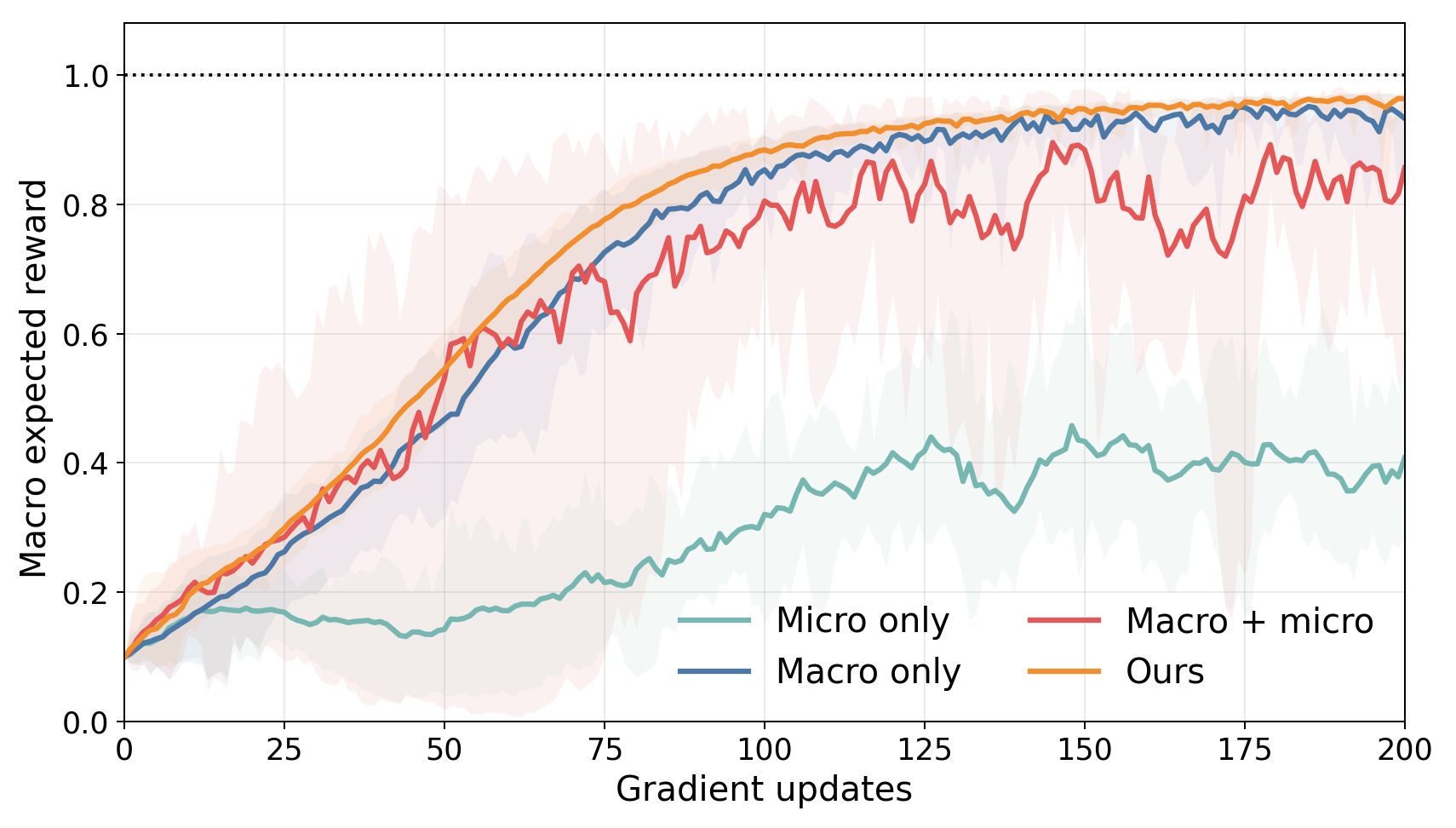}
        \caption{High gradient conflict}
        \label{fig:result-d}
    \end{subfigure}
    \vspace{-5pt} 
    \caption{Macro expected reward with increasing gradient updates for varying gradient conflicts.}
    \label{fig:synth_task}
    \vspace{-15pt} %
\end{figure}
\vspace{-3mm}
\section{Experiments}
\vspace{-10pt}
We analyze \methodname{} on a synthetic setup extending the illustrative example. Each interaction consists of a sequence of micro actions with horizon $T=10$, and the micro action space has $\vert \mathcal{A} \vert=10$ discrete actions that can either improve quality, improve diversity, or have no effect. 
We use a 2-layer MLP with a softmax action head as the policy that gives 20-dim macro and micro gradient vectors.
We simulate varying gradient conflicts by increasing the difference in the macro-micro optima. 
We plot validation performance for 200 batch gradient updates, averaged over 10 seeds. 

\textbf{Baselines}~~
We consider policy gradient baselines that include optimization with micro feedback only \cite{2025sdgrl},  macro feedback only \cite{shao2024deepseekmath}, and a heuristic of micro+macro feedback \cite{feng2026groupingroup} from Eq.~\ref{eq:grad_mix}.

\textbf{Results}~~
Overall, \Cref{fig:synth_task} shows that no single baseline dominates macro performance under varying gradient conflicts. Our adaptive method is competitive and learns more efficiently under all conflict conditions and maintains reduced variance as compared to noisy updates from baselines.
When there is no gradient conflict in \Cref{fig:synth_task}(a) the micro gradient always helps the macro performance. Our method almost matches the macro+micro baseline in this case. Macro only is the slowest because it cannot take advantage of the dense micro feedback and differentiate between high and low value micro actions.
When the gradient conflict is low or medium in \Cref{fig:synth_task}(b) and (c) respectively, the macro+micro baseline starts with an advantage but deteriorates as the training progresses. This demonstrates that training can start with aligned gradients, but later the updates can conflict. Our adaptive method remains at an advantage relative to the baselines.
Finally, when the conflict is high in \Cref{fig:synth_task}(d), our adaptive method approaches the macro only baseline, while the micro only and macro +micro baselines deteriorate significantly due to micro gradient hurting the macro performance.

\section{Conclusion}\label{sec:conclusion}
\vspace{-10pt}
In this work, we proposed \methodname{}, which adaptively uses micro gradients (a) conditional on their alignment with the macro gradient and (b) as a control variate to improve macro performance. 
On a synthetic task, we find that when macro and micro gradients conflict, our adaptive method remains competitive and learns more efficiently as compared to any single existing baseline. 
We will explore challenging benchmarks for long-horizon LLM agent tasks, as well as multi-turn QA, as part of the ongoing project. 

\newpage
\section*{Acknowledgements}
This research was supported in part by NSF Awards IIS-2312865 and OAC-2311521. All content represents the opinion of the authors, which is not necessarily shared or endorsed by their respective employers and/or sponsors.
\section*{Generative AI Usage Statement}
In this work, we used generative AI tool for implementing parts of the code. 
We have not used generative AI to develop the methodology, approach, or any presented claims. We have not used generative AI for writing or designing the framing and structure of this paper.
For coding, we verified accuracy and validity by reviewing the code and the outputs.
All intellectual contributions, code, empirical analyses, and conclusions are solely those of the authors, who take full responsibility for their originality, accuracy, and integrity.
\bibliography{neurips_2026}
\bibliographystyle{unsrt}

\end{document}